\documentclass[10pt]{article}
\usepackage{theta}

\newcommand{\thetaemail}{theta@weightspacelabs.ai}
\newcommand{\weblogo}{\raisebox{-1.5pt}{\includegraphics[height=1.05em]{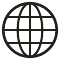}}}
\newcommand{\hflogo}{\raisebox{-1.5pt}{\includegraphics[height=1.05em]{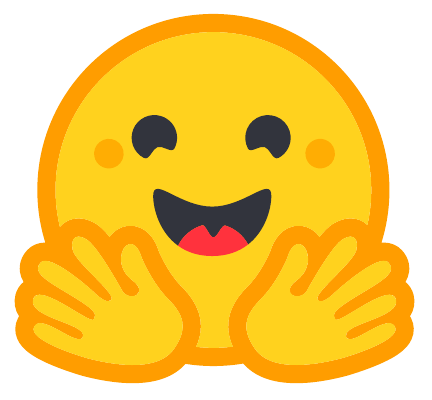}}}
\newcommand{\ghlogo}{\raisebox{-1.5pt}{\includegraphics[height=1.05em]{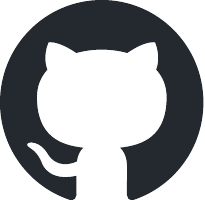}}}

\newcommand{\enc}{\mathrm{enc}}
\newcommand{\dec}{\mathrm{dec}}
\newcommand{\vw}{\mathbf{w}}
\newcommand{\vz}{\mathbf{z}}
\def\x{\ensuremath{\times}\xspace} 
\newcommand{\code}[1]{\texttt{#1}}
\newcommand{\best}[1]{\textbf{#1}}

\title{Theta: A Foundation Model of Neural Networks}
\hypersetup{
  pdftitle={Theta: A Foundation Model of Neural Networks},
  pdfauthor={Boris Knyazev, Urban Lutz, Damian Falk, David Jin, Aron Asefaw, L\'eo Meynent, Moritz Gr\"avinghoff, Tobias Ettling, Konstantinos Tzevelekakis, Rico St\"adeli, Damian Borth}
}

\author{%
  Boris Knyazev$^{\dagger}$ \quad
  Urban Lutz$^{\dagger}$ \quad
  Damian Falk$^{\dagger}$ \quad
  David Jin$^{\dagger}$ \quad
  Aron Asefaw \quad
  L\'eo Meynent \\[2pt]
  Moritz Gr\"avinghoff \quad
  Tobias Ettling \quad
  Konstantinos Tzevelekakis \quad
  Rico St\"adeli \quad
  Damian Borth \\[9pt]
  {\Large{Weight Space Labs}$^{*}$} \\[5pt]
  {\small\color{wslbody} $^{\dagger}$equal contribution \quad$\cdot$\quad
   correspondence: \href{mailto:\thetaemail}{\texttt{\thetaemail}}} \\[9pt]
  {\weblogo}\; {\small\url{https://weightspacelabs.ai/theta/}} \\[2pt]
  {\ghlogo}\; {\small\url{https://github.com/weightspacelabs/theta}} \\[2pt]
  {\hflogo}\; {\small\url{https://huggingface.co/collections/weightspacelabs/theta}}%
}

\begin{document}

\maketitle
\begingroup
\renewcommand{\thefootnote}{\fnsymbol{footnote}}
\footnotetext[1]{BK is also affiliated with the Universit\'e de Montr\'eal and Mila.
DF, AA, LM, MG, TE, KT, RS, DB are also affiliated with the University of St.Gallen.
}
\endgroup

\begin{abstract}
Today's neural networks learn from text, images, or code.
We introduce Theta, a foundation model that learns from neural networks themselves by encoding and decoding their weights directly.
Theta is a family of transformer autoencoders (200M, 1B, and 3B parameters), each pretrained without labels on 170B weight tokens from 50,000 open-weight models, which we curate from a pool of more than 3.2 million models on Hugging Face.
It compresses the weights of an arbitrary network 2\x into a smooth, differentiable latent space and decodes latents back into functional weights.
Although Theta is only pretrained with a reconstruction objective, it shows several capabilities out of the box: (i)~\emph{Embedding}, (ii)~\emph{Reconstruction and refinement}, and
(iii)~\emph{Latent optimization}.
Larger Theta models are better on most tasks, and at equal compute a larger model helps more than more training tokens.
\end{abstract}
\begin{figure}[!b]
  \centering
  \includegraphics[width=\linewidth]{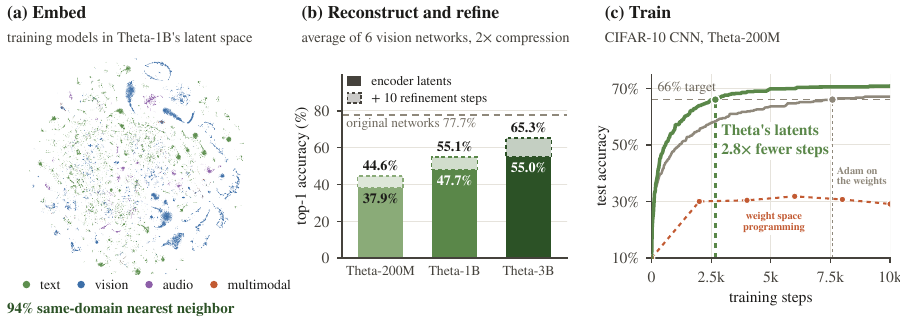}
  \caption{\textbf{Theta's initial capabilities}, after pretraining with a reconstruction objective only.
  \textbf{(a)~Embed:} the nearest neighbor of a model in Theta's latent space is from the same domain 94\% of the time, over the training collection (\cref{sec:embed}).
  \textbf{(b)~Reconstruct and refine:} networks are compressed 2\x, decoded, and refined with 10 gradient steps on their latents, using no training data; the top-1 accuracy, averaged over six vision networks, improves with the size of Theta (\cref{sec:recon,sec:refine}).
  \textbf{(c)~Train:} a small CIFAR-10 CNN trained by running Adam on Theta's latents reaches 66\% test accuracy in 2.8\x fewer steps than Adam on the weights, while weights written directly by an LLM agent (weight space programming; \citealp{takehi2026wsp}) plateau near 30\% (\cref{sec:lopt}).}
  \label{fig:teaser}
\end{figure}

\section{Introduction}
\label{sec:intro}

AI models have always needed long and expensive pretraining, post-training, or fine-tuning to achieve best performance~\citep{openai2023gpt4,grattafiori2024llama3,guo2025deepseekr1,esser2024sd3,simeoni2025dinov3,wan2025video,black2024pi0,abramson2024af3,price2025gencast}.
What if we could simply edit or generate the weights of a neural network model?

The idea that one network can produce or modify the weights of another goes back to the fast weight programmers \citep{schmidhuber1991fastweights,schmidhuber1992fastweights}. Over time, these ideas and, more broadly, the question of what can be learned from neural network weights and how, converged into a research area called \emph{Weight Space Learning}~\citep{schurholt2025wslworkshop,ioannou2026symmetryworkshop,hopkins2026artifactsworkshop} and \citep{han2026survey, wang2026position, ettling2026benchmarking}.~\looseness-1

In parallel, frontier large language models (LLMs) have improved their capabilities to a much wider range of tasks~\citep{anthropic2026fable,openai2026gpt6}.
\citet{takehi2026wsp} revisited the idea of editing, evaluating, and reasoning about neural network weights by directly leveraging these capabilities, calling it \emph{Weight Space Programming}.
For example, recent LLMs can identify which game a reinforcement learning policy was trained on from its raw weights, repair a broken car-driving policy by editing its weights, and synthesize small game-playing policies from scratch.
However, an LLM agent reads weights as text, at about two tokens per weight: repairing the 172k-weight car policy took 355k input tokens in a single turn, and one editing session on a 0.8B-parameter language model accumulated 1.5M tokens~\citep{takehi2026wsplogs}.
Reading every weight of even a small language model would take hundreds of millions to billions of tokens of a frontier model, far more than ordinary fine-tuning costs \citep[\cref{app:cost};][]{gravinghoff2026wsr}.
Tooling such as Python can reduce the token budget, but in its current state weight space programming does not scale.
Rather than using a general LLM with off-the-shelf tools, a model designed to treat \emph{weights as a data modality} could change how neural networks are trained, adapted, or even used at inference.
Yet no such model existed at scale.\looseness-1

We introduce \textbf{Theta}, a foundation model of neural networks.
Theta is a family of transformer autoencoders with 200M, 1B, and 3B parameters, each pretrained on 50,000 open-weight models, curated from more than 3.2 million models on Hugging Face.
It compresses arbitrary models into a compact latent space in which networks can be read and optimized, and potentially edited and generated.
Stable Diffusion \citep{rombach2022ldm} and FLUX \citep{bfl2024flux} do not generate or edit pixels directly: they work in the latent space of an autoencoder, where a small move changes the image in a meaningful way.
Theta offers such a latent space for neural networks, and a network can be moved through it with gradients, in seconds, on one GPU.
Like the first pretrained language models, such as GPT-1~\citep{radford2018gpt1}, Theta is only \emph{pretrained}, with a single unsupervised objective; we expect post-training and fine-tuning for specific tasks to build on it.

Theta's most direct predecessors are a weight-space autoencoder, SANE \citep{schurholt2024sane}, and its successor~\citep{falk2025hubreps}, trained on heterogeneous models collected from public hubs (Hugging Face) instead of lab-made model zoos, an important stepping stone for Theta.
Theta takes the idea to large-scale pretraining on 50,000 models from most domains and up to 3B parameters, and adds a variational latent space and text conditioning.
Summarizing, we present the following \textbf{contributions}:

\begin{itemize}
\vspace{-2pt}
  \item \textbf{Model.} We present Theta, a family of transformer autoencoders of neural network weights with a simple neuron-wise tokenization, a variational bottleneck with 2\x compression, and LAPE, a language-augmented positional embedding (\cref{sec:method}).
  \item \textbf{Data.} We curate 50,000 models (about 170B weight tokens) from more than 3.2M Hugging Face repositories with a quality score built from metadata signals, as well as safety and license screens (\cref{sec:dataset}).
  \item \textbf{Scale.} We pretrain Theta-200M, Theta-1B, and Theta-3B on the full collection and study how model size and training tokens affect downstream behavior (\cref{sec:training,sec:experiments}).
  \item \textbf{Capabilities without task-specific training (\cref{fig:teaser}).} Theta's latent space organizes models by domain and model family (\cref{sec:embed}); Theta reconstructs unseen networks, and a few gradient steps on the latents recover much of the remaining accuracy (\cref{sec:recon,sec:refine}); and optimizing a network through Theta's frozen decoder trains it in fewer steps than Adam on the weights, comparing favorably with NiNo \citep{knyazev2025nino}, a model trained specifically to accelerate optimization (\cref{sec:lopt}).
  \item \textbf{Release.} We release the three models, code examples, and the model zoos used for evaluation\footnote{\url{https://github.com/weightspacelabs/theta}}.
\end{itemize}

\section{Related Work}
\label{sec:related}

\paragraph{Weight space learning.}
Weight space learning studies what can be learned from neural network weights and how \citep{han2026survey,wang2026position}.
Milestones include predicting a network's accuracy from its weights \citep{unterthiner2020predicting,schurholt2021hyperrep}, generating weights with hypernetworks and generative models \citep{knyazev2021ghn,knyazev2023ghn3,schurholt2022hyperrepgen,peebles2022gpt,wang2024pdiff,khan2025oral,liang2025dnd,soro2025igpg,soro2025d2nwg}, symmetry-aware architectures for weights \citep{navon2023dws,zhou2023nfn,kofinas2024neuralgraphs,lim2024gmn,shamsian2024augmentations,putterman2025gl,wolanowsky2026gmnlm}, datasets of model zoos \citep{schurholt2022modelzoos,schurholt2025phasezoo,horwitz2025probex}, scaling weight-space architectures to larger and more diverse models \citep{schurholt2024sane,falk2025zoosize,wang2025rpg}, learning from models in the wild \citep{falk2025hubreps,hanna2026geosane}, aligning weights with the data they were trained on \citep{asefaw2026weightclip}, and, recently, diffusion over humanoid robot policies \citep{cheng2026humanoid}.
Several methods encode weights into a latent space, deterministic or variational, and generate new weights from it \citep{schurholt2021hyperrep,schurholt2022hyperrepgen,schurholt2024sane,wang2024pdiff,soro2025d2nwg,huang2025equigen}.
The field is now working toward shared benchmarks \citep{ettling2026benchmarking} and toward charting the millions of public models as one connected atlas \citep{horwitz2025atlas}.
Theta follows the autoencoding line of SANE \citep{schurholt2024sane} and of \citet{falk2025hubreps} and scales it by more than an order of magnitude in the number, size, and diversity of training models, as well as in the autoencoder size.

\paragraph{Networks that program, generate, and compress other networks.}
The idea that one neural network can produce or change the weights of another is more than three decades old.
In fast weight programmers \citep{schmidhuber1991fastweights,schmidhuber1992fastweights,schmidhuber1993ratio}, a slow network learns by gradient descent to program rapid changes of the fast weights of a second network; Transformers with linearized self-attention are formally equivalent to them \citep{schlag2021linear,schmidhuber2021fwpblog}, and recurrent variants go further \citep{irie2021going}.
Self-referential weight matrices, which read and rewrite \emph{their own} weights \citep{schmidhuber1993selfref,irie2022modern}, build on early work on meta-learning \citep{schmidhuber1987evolutionary}.
A related body of work searches for networks in a \emph{compressed} description of their weights, such as short programs or a few frequency-domain coefficients \citep{schmidhuber1997discovering,koutnik2010compressed,koutnik2013evolving}.
More recently, hypernetworks generate weights with one forward pass \citep{ha2017hypernetworks,zhang2019ghn,knyazev2021ghn,knyazev2023ghn3,faccio2023goal}.
Theta follows this direction: its decoder outputs the weights of other networks, and latent optimization (\cref{sec:lopt}) is a search in a compressed weight space, one that is neither hand-designed nor meta-learned for one task family but learned without labels from 50,000 heterogeneous public models.

\paragraph{LLMs that read and write weights.}
Weight space programming \citep{takehi2026wsp} uses a general-purpose LLM agent to read weights written out as text and to edit them by reasoning.
This requires no weight-specific model, but each edit is a discrete guess, and the cost grows with about two LLM tokens per weight (\cref{app:cost}).
Theta is complementary: a specialized, differentiable tool that an agent, or an agent-based optimizer~\citep{bai2026reactive}, can call.
We compare Theta to weight space programming on a small CNN in \cref{sec:lopt}.

\paragraph{Latent-space and learned optimization.}
Fitting a latent code, or even a whole generator \citep{ulyanov2018dip}, to one given example by gradient descent is a standard tool for generative models of images and shapes \citep{bojanowski2018glo,abdal2019image2stylegan,park2019deepsdf}.
Our latent refinement (\cref{sec:refine}) brings this idea to neural network weights: the example is a trained network, and the generator is Theta's frozen decoder.
Latent spaces have also been optimized for a downstream objective: to adapt a classifier in the meta-learned space of LEO \citep{rusu2019leo}, to design molecules \citep{gomezbombarelli2018chemvae}, and to fit signals as functa \citep{dupont2022functa}.
Learned optimizers such as VeLO \citep{metz2022velo} and Celo \citep{moudgil2025celo} are meta-learned to minimize the task loss over many training runs, and nowcasting models such as NiNo \citep{knyazev2025nino}, our baseline, are trained to predict future weights from optimization trajectories.
Unlike these methods, Theta was never trained to adapt or to optimize: latent optimization uses its latent space as is.

\paragraph{Scaling unsupervised pretraining.}
Our approach follows the success of pretrained language models \citep{radford2018gpt1,radford2019gpt2,brown2020gpt3}, which came from scaling the training data and the model \citep{kaplan2020scaling,hoffmann2022chinchilla} together with research advances that made the scaling work: the Transformer \citep{vaswani2017attention}, memory-efficient attention \citep{dao2022flashattention}, and improved optimizers \citep{jordan2024muon}.
The same recipe has carried over to other modalities, notably vision, where masked autoencoding and self-distillation scale to foundation models without labels \citep{he2022mae,simeoni2025dinov3}.

\section{Theta: Large-Scale Pretraining on Model Weights}
\label{sec:method}

\begin{figure}[t]
  \centering
  \includegraphics[width=\linewidth]{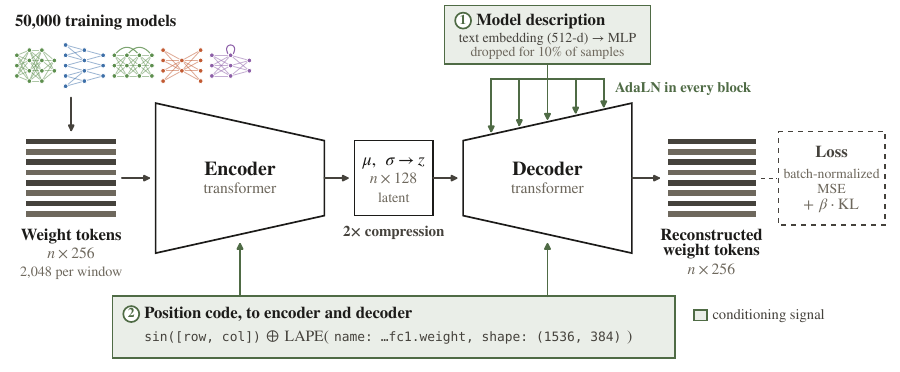}
  \caption{\textbf{Theta's architecture and the two signals that condition it.} The encoder compresses every 256-weight token into a 128-dimensional Gaussian latent and the decoder expands it back (2\x compression). \textbf{(1)}~A text description of the model modulates every decoder block through AdaLN; during pretraining it is dropped for 10\% of the samples, so the decoder also works without a prompt. \textbf{(2)}~The position code of every token, its sinusoidal \code{[row, column]} index concatenated with LAPE (a text embedding of the tensor's name and shape, which also identifies the layer), goes into both stacks (\cref{sec:backbone}).\looseness-1}
  \label{fig:architecture}
\end{figure}

Scaling pretraining is only feasible with unsupervised or self-supervised learning, where no labels need to be collected.
Language models achieve that with next-token prediction.
Theta is instead pretrained to \emph{reconstruct model weights} from a compressed latent embedding (\cref{fig:architecture}), similar to how masked and variational autoencoders learn from images \citep{kingma2014vae,he2022mae}.

\subsection{A token is worth 256 weights}
\label{sec:tokens}

\begin{figure}[t]
  \centering
  \includegraphics[width=\linewidth]{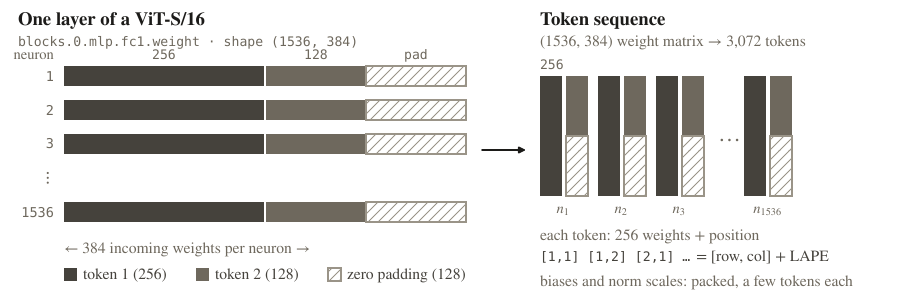}
  \caption{\textbf{Weight tokenization.} Each neuron (row of a weight matrix) is cut into 256-dimensional weight tokens. The ViT-S/16 MLP layer shown has 384 incoming weights per neuron, so each neuron becomes two tokens, the second one half padding; the $(1536, 384)$ matrix becomes 3,072 tokens. Each token carries its \code{[row, column]} position and the LAPE embedding of its tensor.}
  \label{fig:tokenization}
\end{figure}

Language models split text into tokens from a vocabulary of frequent character groups, and vision transformers split images into patches \citep{dosovitskiy2021vit}.
We tokenize weights by slicing every weight matrix into tokens of $k=256$ weights, \emph{row by row, that is, neuron by neuron}, so that the incoming weights of each neuron stay together (\cref{fig:tokenization}).
A wide matrix gets several tokens per row, and a row that does not fill its last token is zero-padded.
One-dimensional parameters, such as LayerNorm weights, are treated like a single row split into 256-weight tokens.
Each token also records its position, \code{[row, column]}, within its tensor; the layer information is encoded separately with LAPE, our language-augmented positional embedding (\cref{sec:backbone}).
Every model thus becomes a $C \times 256$ matrix, where $C$ is the sequence length.
A ResNet-50 (25.6M weights) becomes roughly 100k tokens, and Llama-3.2-1B roughly 4.8M.

\begin{figure}[t]
  \centering
  \includegraphics[width=\linewidth]{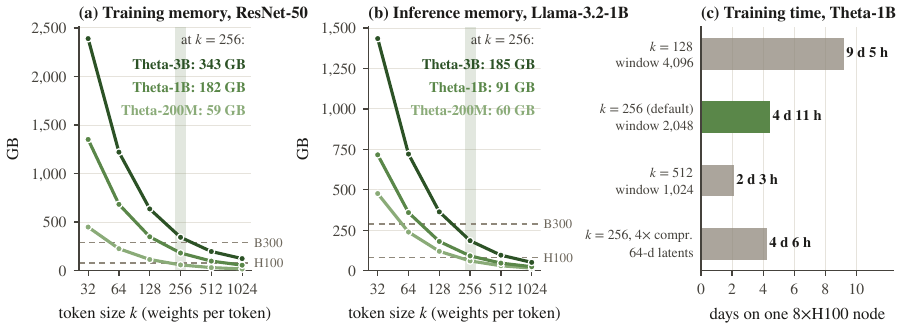}
  \caption{\textbf{Larger tokens make whole networks tractable.} Left and middle: GPU memory needed to process an entire network as one sequence as a function of the token size $k$ (batch size 1, bf16, memory-efficient attention; analytic estimates, \cref{app:tokensize}). Dashed lines: the memory of one H100 (80\,GB) and one B300 (288\,GB). Right: measured time to train Theta-1B for 80k steps on one 8\x H100 node, with the same 524k weights per window at every token size; the last bar is a run with 4\x instead of 2\x compression. In practice Theta trains on windows of 2,048 tokens, so the memory curves describe whole-network processing at inference time and the cost of extending the window.}
  \label{fig:tokensize}
\end{figure}

\paragraph{Why 256?}
A larger token shortens the sequence, which makes large models tractable, but it also packs more information into each token and makes learning more difficult.
\Cref{fig:tokensize} shows the computational side of this trade-off: the memory needed to process a whole network as one sequence for our three backbones, and the measured time to train Theta-1B with different token sizes.
Below 256, the cost grows rapidly; above 256, the savings flatten out while each token gets harder to model.
Coincidentally, 256 is exactly the $16 \times 16$-pixel patch of the original ViT \citep{dosovitskiy2021vit}, which faced the same trade-off between patch size and sequence length.

\subsection{Permutation and other symmetries}
\label{sec:symmetry}

Our tokenization preserves the structure of neurons.
But the neurons of a hidden layer can be permuted without changing the network function, just as nodes can be permuted in a graph \citep{hechtnielsen1990algebraic,navon2023dws}.
Many other weight-space symmetries exist, such as rescaling across ReLUs~\citep{kalogeropoulos2024scale}.\looseness-1

These symmetries matter most when learning from a population of models that share one architecture, because the permutations then become key factors that differentiate the models \citep{ainsworth2023gitrebasin,huh2024platonic}.
This motivated a family of permutation-equivariant weight-space architectures, including neural-graph approaches \citep{navon2023dws,zhou2023nfn,kofinas2024neuralgraphs,lim2024gmn}.
Our setting is different.
In internet-scale pretraining, Theta generally sees each model only once, and the number of distinct architectures is enormous: our collection contains 2,345 unique architecture classes among the 41,479 models that declare one in their metadata, and 1,333 of these classes occur only once.
We therefore let Theta learn the symmetries implicitly.
Computer vision and other fields point the same way: the benefit of built-in invariance or equivariance, such as rotation-equivariant convolutions \citep{cohen2016gcnn}, shrinks as data and compute grow \citep{brehmer2025equivariance,abramson2024af3,sutton2019bitter}.

\subsection{Backbone}
\label{sec:backbone}

Theta is a transformer autoencoder built on SANE \citep{schurholt2024sane}, scaled up and simplified to standard components (\cref{fig:architecture}).

\paragraph{Encoder and decoder.}
A symmetric pair of pre-norm transformer stacks \citep{vaswani2017attention} attends over windows of $n = 2{,}048$ weight tokens,
i.e., $2{,}048 \times 256 = 524$k weights per window.
A network that is longer than one window is processed window by window.

\paragraph{Bottleneck.}
Each 256-dimensional weight token is compressed to a 128-dimensional latent, a 2\x compression of the raw weights.
In our default variational version (cVAE), the encoder predicts a Gaussian posterior and the latents are sampled during training \citep{kingma2014vae}.

\paragraph{Positions and LAPE.}
The \code{[row, column]} index of each token is encoded with projected sinusoids.
Both the encoder and the decoder also see LAPE, our language-augmented positional embedding: the tensor's name and shape, for example ``\code{name: blocks.0.mlp.fc1.weight, shape: (1536, 384)}'', are embedded by a text encoder and concatenated to the position code.
LAPE serves as both the layer embedding, since the layer index is usually part of the module name, and the shape information;
it tells Theta which kind of layer each token comes from, across thousands of naming conventions.

\paragraph{Text conditioning.}
A 512-dimensional embedding of the model's description conditions every decoder block through adaptive LayerNorm (AdaLN) \citep{peebles2023dit}.
The description is dropped for 10\% of the training samples, so the same decoder also works unconditionally, as in classifier-free guidance \citep{ho2022cfg}.
We focus on unconditional decoding; text conditioning nevertheless helps to guide pretraining.\looseness-1

\paragraph{Objective.}
Let $\vw \in \mathbb{R}^{n \times 256}$ be the tokens of one window, $c$ the conditioning signals, $q_\phi(\vz \mid \vw, c)$ the encoder posterior over latents $\vz \in \mathbb{R}^{n \times 128}$, and $\dec_\psi$ the decoder.
Theta minimizes
\begin{equation}
  \mathcal{L}(\phi, \psi) \;=\; \mathbb{E}_{\vz \sim q_\phi(\vz \mid \vw, c)} \big\| \tilde{\vw} - \dec_\psi(\vz, c) \big\|_2^2 \;+\; \beta \, \mathrm{KL}\big( q_\phi(\vz \mid \vw, c) \,\|\, \mathcal{N}(\mathbf{0}, \mathbf{I}) \big),
  \label{eq:loss}
\end{equation}
where $\tilde{\vw}$ are the weights standardized by the statistics of their batch, similar to \citet{falk2025hubreps},
which keeps the loss on a comparable scale across batches, and $\beta$ weights the KL term.
We study the effect of the KL term in \cref{sec:kl}.

\section{Dataset: Quantity vs.\ Quality}
\label{sec:dataset}

Hugging Face hosts more than 3.2 million models (our snapshot is from November 11, 2026).
It is a remarkable resource, with excellent models in every domain.
As candidates we take the 934k models that store their weights in safetensors with the parameter count in their metadata,
the format that is fastest and most reliable to read at this scale.
We score every candidate with a quality metric (\cref{sec:curation}), screen the candidates for safety and license (\cref{sec:safety}), and keep the top 50,000, balanced over four domains (\cref{tab:funnel}).

\begin{table}[b]
  \centering
  \caption{\textbf{From 3.2 million uploads to 50,000 curated training models.} Models remaining after each step.}
  \label{tab:funnel}
  \small
  \begin{tabular}{@{}llrr@{}}
    \toprule
    Step & Criterion & Models & Share of previous step \\
    \midrule
    On Hugging Face & all model repositories & 3,230,084 & -- \\
    Safetensors weights & parameter count in the file metadata & 933,618 & 29\% \\
    Under 3B parameters & up to the size of Qwen2.5-3B & 599,897 & 64\% \\
    Curated training set & top-scored, screened, four balanced sub-collections & 50,000 & 8.3\% \\
    \bottomrule
  \end{tabular}
  \vspace{-20pt}
\end{table}

\begin{wrapfigure}{r}{0.42\textwidth}
  \centering
  \vspace{-20pt}
  \includegraphics[width=0.8\linewidth]{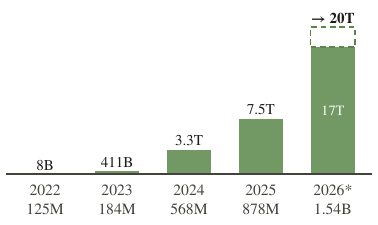}
  \caption{\textbf{Weight tokens uploaded to the Hugging Face Hub per year} (256 weights each), for the models whose safetensors weights declare a parameter count; below each year, the median model size. $^*$2026 covers January to November 11; the dashed outline projects it to the end of the year.}
  \label{fig:hub}
\end{wrapfigure}

\runin{The Hub keeps growing, and its models keep getting bigger.}
The number of new models per year is leveling off: 1.10M in 2025, and about 1.13M projected for 2026 (\cref{fig:hubmodels} in the appendix).
The weights they contain are growing significantly faster.
In tokens of 256 weights, uploads went from 0.4 trillion (T) in 2023 to 3.3T in 2024, 7.5T in 2025, and about 20T projected for 2026: more than doubling every year (\cref{fig:hub}).
The median model with safetensors weights grew from 125M parameters in 2022 to 1.5B in 2026, and half of these models have at least 1B parameters.
The Hub is also a rich family tree: 29\% of all models declare a parent model (11.5\% fine-tunes, 10.4\% adapters, 6.3\% quantized copies, 0.5\% merges), a structure that makes it possible to chart the world's models as one connected atlas \citep{horwitz2025atlas}.

\begin{figure}[t]
  \centering
  \includegraphics[width=\linewidth]{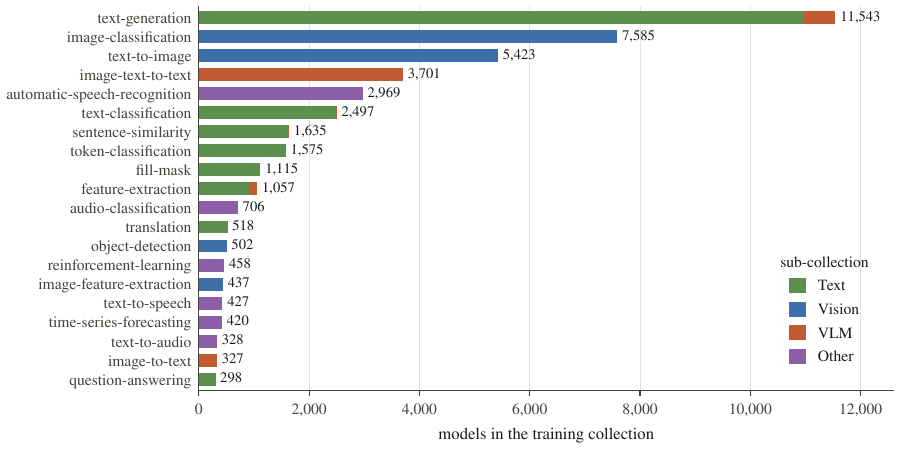}
  \caption{\textbf{What the training models do.} Models per pipeline task, top 20 of 58 tags, by sub-collection. Another 38 tasks, from depth estimation to graph machine learning, are not shown, and 4,316 models in ``other'' have no pipeline tag (mostly T5, Llama, and OLMo checkpoints whose tag is missing from the model card).}
  \label{fig:tasks}
\end{figure}

\runin{Composition.}
The curated collection totals about 170B weight tokens\footnote{Token count $=$ total weights $/\,256$. Using the mean number of parameters per model in each sub-collection: $(20\text{k text} \times 701\text{M} + 15\text{k vision} \times 1.21\text{B} + 5\text{k VLM} \times 837\text{M} + 10\text{k other} \times 640\text{M}) / 256 \approx 42.8\text{T} / 256 \approx 167\text{B}$ tokens.} and spans four sub-collections: text (20,000 models), vision (15,000), vision-language (VLM; 5,000), and ``other'' (10,000), which covers speech, audio, reinforcement learning policies, time series, and more.
Every model appears generally once, and every sub-collection is limited to models of up to about 3B parameters (a few larger models still make it into the collection because of wrong metadata).
The collection covers 55 of the 57 official Hugging Face pipeline tasks.
Text generation and image classification dominate, as they do on the Hub, but the long tail is broad (\cref{fig:tasks}).

\subsection{Model sizes}
\label{sec:sizes}

The models range from 3.6 thousand to tens of billions of parameters, with a median of 282M.
Compared with the Hub, our collection leaves out the 7B--70B LLM checkpoints, which are well represented on the Hub but beyond the sizes we target for the first model, and covers the range up to a few billion parameters more evenly (\cref{fig:sizes}a).
Within the collection, vision is the most bimodally distributed domain (\cref{fig:sizes}b): its median of 86M parameters sits at the bottom of an interquartile range that reaches 2.6B, because most image classifiers are small, while the diffusion models (about a third of the vision set) sit in the billions.
\Cref{fig:sizes} and the statistics per sub-collection (\cref{tab:sizes}) are in \cref{app:dataset}.

\subsection{Curation and scoring}
\label{sec:curation}

\begin{figure}[t]
  \centering
  \includegraphics[width=0.7\linewidth]{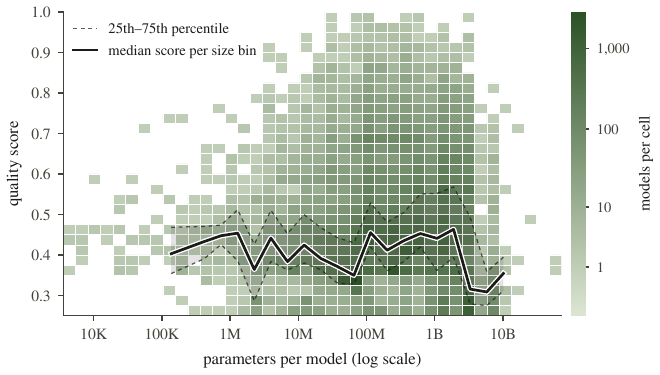}
  \caption{\textbf{The quality score barely depends on model size.} Overall quality score against the number of parameters for all 50,000 models. Shade: number of models per cell; line: median score per size bin; band: 25th--75th percentile.}
  \label{fig:score}
\end{figure}

Not every uploaded model is equally valuable for learning, so we curate the collection.
Each candidate model gets a quality score that averages four equally weighted categories, built from eleven signals:
\begin{itemize}
  \item \textbf{Popularity:} all-time downloads, likes, and trending score.
  \item \textbf{Originality:} how distinctive the model card is (template cards score lower) and whether it links to an arXiv paper.
  \item \textbf{Influence:} how many models derive from it, and whether it is a base model.
  \item \textbf{Documentation:} reported evaluation results and core metadata (library, task, datasets, architecture).
\end{itemize}
We also leave out duplicate re-uploads, quantized checkpoints, models from libraries we cannot read yet, and checkpoints above 200\,GB.
Among the selected models, the quality score barely depends on model size (\cref{fig:score}).

\paragraph{Why not mostly small models?}
The networks we currently evaluate on are small: CNNs with about 15k weights, and ResNets and ViT-S with 11--26M.
More training models of that size would bring the collection closer to this target distribution.
On the Hub, though, most models and most of the activity are at larger sizes (\cref{fig:sizes}a), where the community builds and shares its strongest models.
To reach 50,000 high-quality models across all domains, we therefore also include larger ones, up to about 3B parameters.
More models also mean more diversity: more architectures, tasks, and domains for Theta to learn from.

\subsection{Safety and license screening}
\label{sec:safety}

A model pretrained on public weights may inherit the properties of those weights, so in addition to the quality score we screen the collection on two further axes.

\paragraph{Safety.}
We use an LLM, Qwen3-235B-A22B-Instruct-2507 \citep{yang2025qwen3}, to read the model card (README) of each candidate and to flag repositories whose stated purpose or content is unsafe, and we remove the flagged repositories from the pool.
The screen is based on what a repository declares about itself, so it complements, rather than replaces, the provenance signals of the quality score.

\paragraph{Licenses.}
We keep only repositories with commercially friendly licenses and exclude those under non-commercial or otherwise restrictive terms, for example all Creative Commons NonCommercial (CC BY-NC) variants.
Permissive licenses dominate the resulting collection: Apache-2.0 (35.8\% of the 50,000 models) and MIT (13.0\%) are the two most common license tags.
Restricting the collection in this way costs some coverage, but it aligns the released Theta models with the intentions of the model providers.

\subsection{Effect of curation}
\label{sec:curation-effect}

Curation also saves storage.
The 50,000 curated models make up about 170B tokens of 256 weights, roughly 90\,TB in float16 or 175\,TB in float32, the two formats most checkpoints are stored in.
All ${\sim}600$k models under 3B parameters with safetensors weights add up to about 1.3T tokens, 0.7--1.4\,PB: roughly 8\x more to store and stream.
In our preliminary benchmarks, pretraining on the curated collection gave better or comparable performance to pretraining on our uncurated collection.

\section{Scaling and Pretraining}
\label{sec:training}

Along with Theta-3B, we release two smaller models, Theta-200M and Theta-1B\footnote{\url{https://huggingface.co/collections/weightspacelabs/theta}}, each pretrained on the full collection (\cref{tab:training}).
\Cref{sec:experiments} compares all three backbones.

\paragraph{Pretraining details.}
Every run consists of 80,000 steps of 1,024 windows $\times$ 2,048 tokens, which is 168B tokens: about one pass over the full collection (${\approx}170$B tokens).
\begin{itemize}
  \item \textbf{Optimizer:} Muon \citep{jordan2024muon} (learning rate $2\times10^{-3}$) for weight matrices and AdamW \citep{loshchilov2019adamw} for everything else, with weight decay 0.1, cosine decay, and 2,000 warm-up steps.
  \item \textbf{Batch:} a global batch of 1,024 windows (2.1M tokens), with a window of 2,048 tokens.
  \item \textbf{Objective:} \cref{eq:loss} with $\beta = 2\times10^{-4}$ / $3\times10^{-4}$ / $6\times10^{-4}$ for Theta-200M / 1B / 3B, ramped linearly over the first 20k steps.
  \item \textbf{Hardware:} each run uses a single node of 8\x H100 (80\,GB); the 3B backbone trains in fp8.
\end{itemize}

\begin{table}[t]
  \centering
  \caption{\textbf{Architecture, optimization, and cost of the three released models.} Compute is estimated analytically and throughput is a lower bound (\cref{app:compute}). For reference, GPT-2 with 1.5B parameters \citep{radford2019gpt2} is estimated to have used $1.9\times10^{21}$ FLOPs for training, assuming about 210B training tokens \citep{epoch2026notable}.}
  \label{tab:training}
  \small
  \begin{tabular}{@{}lccc@{}}
    \toprule
     & Theta-200M & Theta-1B & Theta-3B \\
    \midrule
    Parameters ($N$) & 0.20B & 0.91B & 3.17B \\
    Hidden size & 1,024 & 1,536 & 3,072 \\
    Layers (encoder + decoder) & 8 + 8 & 16 + 16 & 14 + 14 \\
    Attention heads (dimension 128) & 8 & 12 & 24 \\
    Token size / latent size per token & 256 / 128 & 256 / 128 & 256 / 128 \\
    Window $\times$ global batch & 2,048 $\times$ 1,024 & 2,048 $\times$ 1,024 & 2,048 $\times$ 1,024 \\
    \midrule
    Muon learning rate (matrix parameters) & $2\times10^{-3}$ & $2\times10^{-3}$ & $2\times10^{-3}$ \\
    AdamW learning rate (other parameters) & $3\times10^{-4}$ & $2\times10^{-4}$ & $1\times10^{-4}$ \\
    KL weight $\beta$ & $2\times10^{-4}$ & $3\times10^{-4}$ & $6\times10^{-4}$ \\
    Precision & bf16 & bf16 & fp8 \\
    \midrule
    Pretraining tokens ($D$) & 170B & 170B & 170B \\
    Tokens per parameter ($D/N$) & 839 & 184 & 53 \\
    Wall-clock time (8\x H100) & 31 h & 107 h & 227 h \\
    GPU-hours & 248 & 856 & 1,819 \\
    Compute (FLOPs) & $2.7\times10^{20}$ & $1.1\times10^{21}$ & $3.5\times10^{21}$ \\
    Throughput per GPU (TFLOP/s) & 303 & 362 & 542 \\
    Final loss & 0.328 & 0.236 & 0.165 \\
    \bottomrule
  \end{tabular}
\end{table}

\begin{figure}[t]
  \centering
  \includegraphics[width=\linewidth]{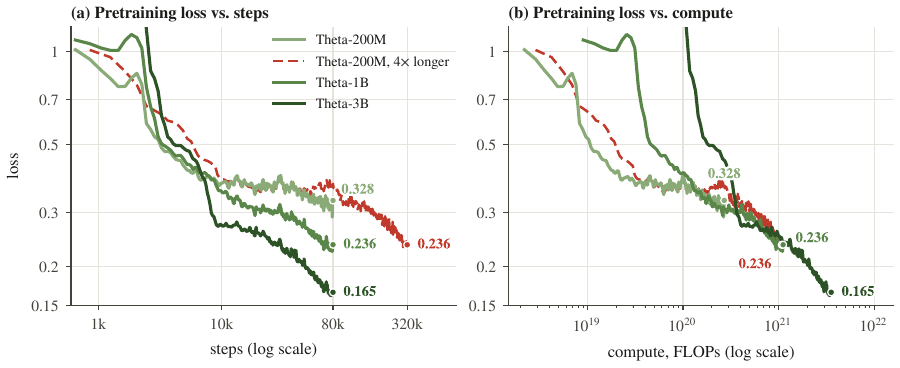}
  \caption{\textbf{Pretraining Theta-200M, 1B, and 3B.} Reconstruction loss (running median) against steps (left) and against compute (right), on log scales; the final loss of each run is printed at its end. Dashed red: Theta-200M trained four times as long (320k steps), with about the compute of Theta-1B.}
  \label{fig:training}
\end{figure}

\paragraph{Why we plot the training loss.}
Theta trains in the \emph{infinite-data regime}: 170B tokens is about one pass over the collection, so almost every window is new when the model sees it.
Its training loss therefore behaves like a held-out loss.
It is also logged every 50 steps and is much less noisy than our periodic validation runs.
At the end, the loss decreases with model size, from 0.328 for Theta-200M to 0.236 for Theta-1B and 0.165 for Theta-3B (\cref{fig:training}).

\paragraph{A longer run for the small model.}
To separate the effect of model size ($N$) from that of pretraining tokens ($D$), we also train Theta-200M on a 4\x longer schedule (320k steps, about 670B tokens).
This run uses $1.08\times10^{21}$ FLOPs, about as much as Theta-1B ($1.11\times10^{21}$).
Its final loss (0.236) is level with that of Theta-1B, but it has seen the collection about four times, so its training loss no longer stands in for a held-out loss.
We compare it with the released models on downstream tasks in \cref{sec:refine}.

\section{Experiments}
\label{sec:experiments}

Evaluation in weight space learning is still fragmented, with almost every paper using its own models, tasks, and metrics \citep{ettling2026benchmarking}.
We therefore evaluate Theta on standard, publicly available networks, such as ImageNet classifiers \citep{deng2009imagenet}, but also on unseen networks from the zoo of \cite{schurholt2022modelzoos} and our own vision and language model zoos that we release for reproducibility\footnote{\url{https://huggingface.co/collections/weightspacelabs/eval-model-zoos}}. 
Unless stated otherwise, we compare Theta-200M, Theta-1B, and Theta-3B at the end of pretraining (80k steps); all three are cVAEs and are used without a text description, i.e., unconditionally.
Detailed setups are in \cref{app:experiments}.

\subsection{Embedding models}
\label{sec:embed}

\begin{figure}[t]
  \centering
  \includegraphics[width=\linewidth]{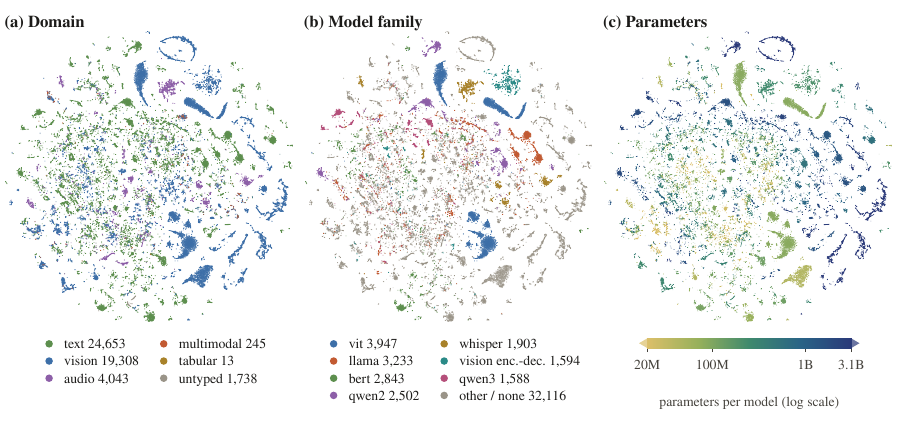}
  \caption{\textbf{The training models in Theta's latent space.} One dot per model: the mean of its Theta-1B latents, projected to 2D with t-SNE (cosine distance). The same map is colored by domain, by model family (the seven most common ones), and by the number of parameters (log scale); the legends give the number of models per group. The domain comes from each model's Hugging Face metadata (e.g., model's architecture class), which is slightly different from the four curation sub-collections of \cref{sec:dataset}.}
  \label{fig:population}
\end{figure}

Theta's encoder turns any network into latent embeddings, one per weight token.
Their mean is a single 128-dimensional vector per model: a compact fingerprint that can be compared, searched, and clustered, regardless of the architecture.
We embed the models of the training collection and project the vectors to 2D with t-SNE \citep{vandermaaten2008tsne} (\cref{fig:population}).
No labels are used for either the embedding or the projection.
Inspired by the Model Atlas~\citep{horwitz2025atlas}, this provides a latent space visualization of all models used for training.

\paragraph{Without labels, the latent space sorts the collection by what the models do.}
We use every model as a query and check whether its nearest other model (exact search with cosine distance on the pooled vectors, not on the 2D t-SNE map) has the same label (\cref{tab:nn}).
In Theta-3B's latent space, the nearest neighbor shares the query's domain 94.3\% of the time and its model family 90.9\% of the time, against 89.5\% and 86.0\% for the mean of the model's raw weight tokens.
Chance is about 40\% for the domain and below 1\% for the model family, one of about 1,800.
The raw tokens already score high because fine-tunes of the same base model sit next to each other in any space; Theta's latent space adds a few points on top without being trained for that, while also compressing the model further, which suggests that the learned space is useful.

\begin{table}[t]
  \centering
  \caption{\textbf{Nearest-neighbor agreement (\%)} over the training collection: how often the nearest other model has the same domain (six values) or model family (the Hugging Face config \code{model\_type}, about 1,800 values) as the query. One vector per model: the mean of its raw 256-weight tokens, or the mean of its 128-dimensional Theta latents.}
  \label{tab:nn}
  \small
  \begin{tabular}{@{}lccc@{}}
    \toprule
    Representation & Dimensions & Same domain & Same model family \\
    \midrule
    Chance & -- & ${\approx}40$ & ${<}1$ \\
    Raw weight tokens (mean) & 256 & 89.5 & 86.0 \\
    Theta-200M latents (mean) & 128 & 93.7 & 90.8 \\
    Theta-1B latents (mean) & 128 & 94.0 & 90.7 \\
    Theta-3B latents (mean) & 128 & \best{94.3} & \best{90.9} \\
    \bottomrule
  \end{tabular}
\end{table}

\subsection{Reconstruction}
\label{sec:recon}

Can a model survive a round trip through Theta?
We slice a trained neural network into $n = 2{,}048$-token windows, encode every window, decode it back with no text description, and evaluate the decoded network as it is, on the test set of the original network.
The latents are a 2\x compression of the weights.
For networks with BatchNorm \citep{ioffe2015batchnorm} we recompute the BatchNorm statistics on a few unlabeled batches of images.
Without this step, small weight errors shift the activation statistics and accuracy collapses to chance, even when the weights themselves are reconstructed closely.

\paragraph{Networks.}
We evaluate Theta on six vision networks with three architectures \citep{he2016resnet,dosovitskiy2021vit}.
Two  come from the model zoos of \cite{schurholt2022modelzoos} (ResNet-18 on CIFAR-10 and CIFAR-100); one we trained and collected ourselves (ViT-S on CIFAR-10).
These zoos are not part of Theta's training collection, so Theta has never seen these networks; we mark them ``unseen''.
The other three are public ImageNet classifiers: a ResNet-18, a ResNet-50, and a ViT-S (torchvision and timm weights), which may well be in the training collection.
Theta should reconstruct seen and unseen networks about equally well: it trains in the infinite-data regime and sees each model about once (\cref{sec:training}), so it cannot memorize individual models.
We also evaluate a small GPT-2-style language model (6 layers, width 128, 7.75M parameters) that we trained on LM1B \citep{chelba2013lm1b}, following the language model setup of NiNo \citep{knyazev2025nino} but with Muon \citep{jordan2024muon}; it is released as our language model zoo, which is also not part of Theta's training collection.\looseness-1

\begin{table}[t]
  \centering
  \caption{\textbf{Reconstruction and latent refinement.} Top-1 accuracy (\%) of the network decoded from the encoder latents (``enc.'') and after 10 refinement steps on the latents (``+10''); last row: next-token loss, where lower is better (a uniform guess over the vocabulary scores 10.8). ``Unseen'' networks come from the model zoos of \citet{schurholt2022modelzoos} and from our own vision and language model zoos, and are not in Theta's training collection. Single runs. Best result per row and setting in bold.}
  \label{tab:recon}
  \small
  \setlength{\tabcolsep}{5pt}
  \begin{tabular}{@{}llc cc cc cc@{}}
    \toprule
     & & & \multicolumn{2}{c}{Theta-200M} & \multicolumn{2}{c}{Theta-1B} & \multicolumn{2}{c}{Theta-3B} \\
    \cmidrule(lr){4-5} \cmidrule(lr){6-7} \cmidrule(l){8-9}
    Network & Dataset & Original & enc. & +10 & enc. & +10 & enc. & +10 \\
    \midrule
    ResNet-18 & CIFAR-10 (unseen)  & 86.3 & 79.0 & 80.6 & 82.0 & 82.7 & \best{83.0} & \best{84.4} \\
    ResNet-18 & CIFAR-100 (unseen) & 69.6 & 59.1 & 63.2 & 58.2 & \best{65.9} & \best{60.3} & 65.4 \\
    ViT-S     & CIFAR-10 (unseen)  & 85.1 & 39.2 & 60.9 & 64.1 & 74.7 & \best{73.3} & \best{81.8} \\
    ResNet-18 & ImageNet           & 69.7 & 34.0 & 42.6 & 45.8 & 54.1 & \best{52.3} & \best{62.4} \\
    ResNet-50 & ImageNet           & 76.3 & 16.2 & 19.9 & 35.8 & 52.7 & \best{60.4} & \best{67.4} \\
    ViT-S     & ImageNet           & 79.4 & 0.1 & 0.1 & 0.3 & 0.6 & \best{0.8} & \best{30.6} \\
    \midrule
    \multicolumn{2}{@{}l}{Average over the six networks} & 77.7 & 37.9 & 44.6 & 47.7 & 55.1 & \best{55.0} & \best{65.3} \\
    \midrule
    GPT-2 (6 layers $\times$ 128) & LM1B (unseen; $\downarrow$) & 4.75 & 7.69 & 6.28 & 7.55 & 6.21 & \best{6.49} & \best{5.75} \\
    \bottomrule
  \end{tabular}
\end{table}

\paragraph{A larger Theta reconstructs better.}
From the encoder latents alone, the decoded networks reach 37.9\% $\rightarrow$ 47.7\% $\rightarrow$ 55.0\% top-1 accuracy on average with Theta-200M, 1B, and 3B, against 77.7\% for the originals (\cref{tab:recon}).
Accuracy rises with size on 5 of the 6 networks.
The gain is largest on ImageNet ResNet-50: 16.2\% $\rightarrow$ 35.8\% $\rightarrow$ 60.4\% top-1 (original 76.3\%).
ImageNet ViT-S is not recovered from the encoder latents by any size, but refinement, discussed next, changes that.

\paragraph{Reconstructing all 50,000 training models.}
We also encode and decode every model of the training collection and measure how close the decoded weights are to the originals ($R^2$ per model).
With Theta-3B, the median model is reconstructed with $R^2 = 0.87$, and 80\% of the models lie between 0.68 and 0.95.
Vision reconstructs best (0.91), followed by text and audio (0.86).
The smaller models are somewhat worse (median $R^2$ of 0.80 with Theta-1B and 0.70 with Theta-200M), and text gains the most from size.
With Theta-3B, 682 models fall below zero, mostly time-series models (TimesFM) and Florence-2 models.
We leave a functional analysis of other domains to future studies.

\subsection{Latent refinement}
\label{sec:refine}

\begin{figure}[t]
  \centering
  \includegraphics[width=\linewidth]{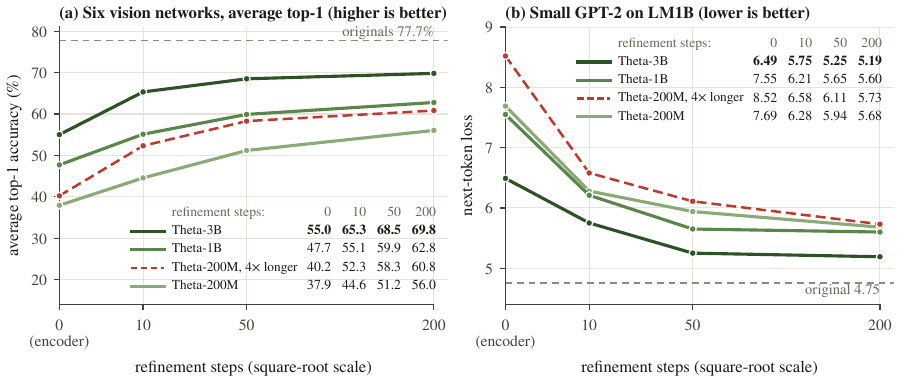}
  \caption{\textbf{More refinement steps, closer to the original.} Left: top-1 accuracy averaged over the six vision networks of \cref{tab:recon} against the number of refinement steps (0 = encoder latents; square-root scale). Right: next-token loss of the small GPT-2 (unseen), where lower is better. Dashed red curves: Theta-200M trained four times as long (320k steps), with about the compute of Theta-1B. Dashed horizontal lines: the original networks.}
  \label{fig:steps}
\end{figure}

The encoder's latents are a starting point, not the final result.
Theta's decoder is differentiable, so we can optimize the latents of a single network until the decoded weights match the original weights more closely.
Given the tokens $\vw$ of a network and its encoder latents $\vz_0 = \enc(\vw)$, we run Adam \citep{kingma2015adam} on the latents through the \emph{frozen} decoder,
\begin{equation}
  \vz^\star \;=\; \arg\min_{\vz} \; \big\| \vw - \dec(\vz) \big\|_2^2 , \qquad \vz \text{ initialized at } \vz_0,
  \label{eq:refine}
\end{equation}
with the squared weight error normalized per window.
This \emph{latent refinement} uses only the original weights: no data from the original model's training, and Theta's parameters stay frozen.
The refined latents are still a 2\x compression of the network.
Ten optimization steps already give a large part of the gain, so 10 steps is our default; \cref{fig:steps} also shows how far 50 and 200 steps go.
As before, ResNets get their BatchNorm statistics re-estimated on unlabeled images.

\paragraph{Ten steps recover much of the accuracy, and a larger Theta model recovers more.}
With Theta-3B, ImageNet ResNet-50 goes from 60.4\% to 67.4\% top-1 after 10 steps (original 76.3\%).
Averaged over the six networks, 10 steps reach 44.6\% $\rightarrow$ 55.1\% $\rightarrow$ 65.3\% top-1 for Theta-200M, 1B, and 3B (originals 77.7\%).
ImageNet ViT-S shows the biggest effect of size: it stays out of reach for Theta-200M (0.1\%) and Theta-1B (0.6\%), while Theta-3B brings it to 30.6\% in 10 steps.
A larger Theta also needs fewer steps (\cref{fig:steps}).

\paragraph{Theta generalizes to other domains, too.}
The same refinement works on the small GPT-2-style language model from our own language model zoo, which Theta has also never seen (last row of \cref{tab:recon}).
Ten refinement steps bring its next-token loss from 6.5--7.7 with the encoder latents to 5.8--6.3, toward the original 4.75; a uniform guess over the vocabulary scores 10.8.
Here too the larger Theta is better, most clearly Theta-3B.

\paragraph{Model size ($N$) or pretraining tokens ($D$)?}
The dashed red curves in \cref{fig:steps} are the Theta-200M trained four times as long (\cref{sec:training}), which used about as much compute as Theta-1B.
This longer run is better than the 80k-step Theta-200M at every step count (52.3\% against 44.6\% after 10 steps), but stays below Theta-1B (55.1\%) at about the same compute, and on the small GPT-2 it is slightly worse than the 80k-step Theta-200M (loss 6.58 against 6.28 after 10 steps).
At equal compute, the budget is better spent on a larger Theta than on more tokens, in line with the scaling laws of language models \citep{kaplan2020scaling,hoffmann2022chinchilla}.
All our runs see many more tokens per parameter ($D/N$ of 53 for Theta-3B, 184 for Theta-1B, 839 for Theta-200M, and 3,355 for the longer run) than the roughly 20 that \citet{hoffmann2022chinchilla} found compute-optimal for language models.
This further suggests that Theta should be scaled up more in model size than in token count.

\subsection{Latent optimization}
\label{sec:lopt}

Refinement optimizes latents to match known weights.
We can also optimize them for a task: train a network by running Adam on Theta's latents of that network instead of on its weights, with the task's own loss $\ell$.
Starting from a standard random initialization $\vw_0$ with latents $\vz_0 = \enc(\vw_0)$, the weights are parametrized as
\begin{equation}
  \vw(\vz) \;=\; \vw_0 + \dec(\vz) - \dec(\vz_0), \qquad \min_{\vz} \; \ell\big(\vw(\vz)\big),
  \label{eq:lopt}
\end{equation}
so training starts exactly at the usual initialization $\vw_0$.
Theta stays frozen, and it was never trained to optimize models.

\paragraph{Shell constraint.}
Theta's prior is a unit Gaussian in 128 dimensions, so the expected norm of a latent token is $\sqrt{128} \approx 11.3$, and the encoded tokens of both randomly initialized and trained networks lie close to this shell.
Plain latent optimization drifts away from it: on the CNN below, the token norm roughly doubles within 5,000 steps.
Inspired by WeightCLIP \citep{asefaw2026weightclip}, which constrains refined latents to a hyperspherical shell, we add a \emph{shell constraint}: every latent token is held at the prior norm for the first 1,500 steps, after which the latents are free and only the decoder's input is rescaled to that norm.
We report results both without it (``plain'') and with it.

\paragraph{Tasks and baselines.}
We use three small tasks (details in \cref{app:lopt}): the CIFAR-10 CNN of NiNo \citep{knyazev2025nino} (C10-16; 14,666 weights; target 66\% test accuracy), a tiny ViT on CIFAR-10 (108,554 weights), and a small MLP on the Higgs tabular task \citep{baldi2014higgs} (6,146 weights).
The metric is the first training step at which the test accuracy reaches the target, as a median over 10 random initializations, and the speedup is the ratio of the reference Adam's steps to the method's steps.
We compare with:
(i)~\emph{Adam on the weights}, at the learning rate published for the task where one exists (0.003 on the CNN, NiNo's setup) and at a rate and schedule tuned on separate seeds;
(ii)~\emph{NiNo} \citep{knyazev2025nino}, a learned model that periodically nowcasts the weights from their recent trajectory and that was trained for this kind of task; we run its published checkpoint with its own code on top of tuned Adam;
(iii)~a \emph{random decoder}, where Theta's decoder is replaced by one fixed random $128 \times 256$ matrix $\mathbf{R}$ shared by every token, $\vw = \vw_0 + \vz \mathbf{R}$, with everything else as for plain latent optimization.

\begin{figure}[t]
  \centering
  \includegraphics[width=\linewidth]{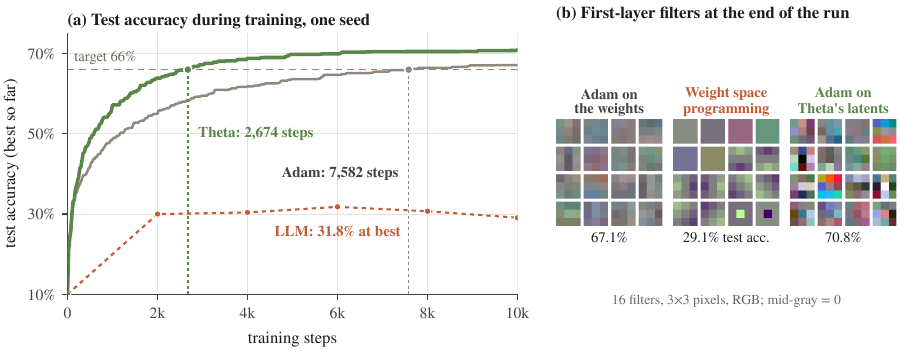}
  \caption{\textbf{Training in Theta's latent space, compared with Adam on the weights and with weights written by an LLM.} The same small CNN on CIFAR-10, from the same random initialization (one seed). Left: test accuracy during training for Adam on the weights, for Adam on Theta's latents decoded by the frozen Theta-200M (with the shell constraint), and for weight space programming \citep{takehi2026wsp}, where an LLM agent writes every weight itself (six recorded versions, drawn one per 2,000 steps). Right: the 16 filters of the first convolutional layer at the end of the run ($3\times3$ pixels, RGB; mid-gray is zero), with the test accuracy at that point (best so far for the two trained networks; the LLM's last version scores 29.1\%, its best one 31.8\%). Over 10 seeds, the latent run reaches 66\% test accuracy in 2.8\x fewer steps than Adam (median 2,822 against 7,934).}
  \label{fig:cnn}
\end{figure}

\begin{table}[t]
  \centering
  \caption{\textbf{Latent optimization: steps to reach the target test accuracy} (median of 10 seeds; lower is better) and, in parentheses, the speedup over the reference Adam of each task, marked with $^\star$: Adam at the published rate on the CNN (NiNo's setup) and tuned Adam on the other two tasks. The last column is the geometric mean of the three speedups. NiNo runs outside its published scope on the ViT (\cref{app:lopt}). We compare steps, not time (\cref{sec:limitations}). Best result per column in bold.\looseness-1}
  \label{tab:lopt}
  \small
  \setlength{\tabcolsep}{5pt}
  \begin{tabular}{@{}l rl rl rl c@{}}
    \toprule
    Method & \multicolumn{2}{c}{CIFAR-10 CNN} & \multicolumn{2}{c}{Tiny ViT} & \multicolumn{2}{c}{Higgs MLP} & Geo.\ mean \\
    \midrule
    \multicolumn{8}{@{}l}{\emph{Optimization in weight space}} \\
    Adam, published rate (0.003) & 7,934$^\star$ & (1.00\x) & -- & & -- & & -- \\
    Adam, tuned                  & 5,804 & (1.37\x) & 3,060$^\star$ & (1.00\x) & 1,730$^\star$ & (1.00\x) & 1.11\x \\
    NiNo \citep{knyazev2025nino} on tuned Adam & 3,542 & (2.24\x) & 3,200 & (0.96\x) & 1,450 & (1.19\x) & 1.37\x \\
    \midrule
    \multicolumn{8}{@{}l}{\emph{Latent optimization, plain}} \\
    Random decoder & 5,656 & (1.40\x) & 3,230 & (0.95\x) & 2,070 & (0.84\x) & 1.04\x \\
    Theta-200M     & 3,534 & (2.25\x) & 2,860 & (1.07\x) & 1,780 & (0.97\x) & 1.33\x \\
    Theta-1B       & 5,037 & (1.58\x) & 3,150 & (0.97\x) & 1,430 & (1.21\x) & 1.23\x \\
    Theta-3B       & 3,766 & (2.11\x) & \best{2,540} & (\best{1.20\x}) & 1,400 & (1.24\x) & 1.46\x \\
    \midrule
    \multicolumn{8}{@{}l}{\emph{Latent optimization with the shell constraint}} \\
    Theta-200M     & \best{2,822} & (\best{2.81\x}) & 2,650 & (1.15\x) & 1,420 & (1.22\x) & \best{1.58\x} \\
    Theta-1B       & 4,614 & (1.72\x) & 2,970 & (1.03\x) & 1,320 & (1.31\x) & 1.32\x \\
    Theta-3B       & 3,534 & (2.25\x) & 2,690 & (1.14\x) & \best{1,280} & (\best{1.35\x}) & 1.51\x \\
    \bottomrule
  \end{tabular}
\end{table}

\paragraph{Theta trains the CNN in fewer steps than Adam and NiNo.}
On the small CIFAR-10 CNN, plain latent optimization with Theta-200M reaches 66\% test accuracy in 3,534 steps, 2.2\x fewer than Adam at the published rate (7,934), and the shell constraint brings it to 2,822 steps, \textbf{2.8\x fewer} (\cref{fig:cnn,tab:lopt}).
Theta-3B is close behind (2.1\x plain, 2.2\x with the shell).
The gain is not an artifact of an untuned baseline: Adam at its tuned rate of 0.006 still needs 5,804 steps, so Theta-200M with the shell constraint is 2.1\x faster than tuned Adam, and a cosine decay does not help Adam on this task (\cref{app:lopt}).
NiNo, which was trained on optimization trajectories for this kind of task, reaches the target in 3,542 steps on top of tuned Adam (3,854 at the published rate).
Plain latent optimization with Theta-200M is thus level with NiNo (3,534 steps), and with the shell constraint it is faster than NiNo on 9 of the 10 seeds (by a median of 932 steps per seed).

\paragraph{The largest Theta is the fastest on the other two tasks.}
The gains do not yet grow uniformly with Theta's size, but on the tiny ViT and on the Higgs MLP, plain latent optimization with Theta-3B needs 1.2\x fewer steps than tuned Adam.
NiNo gives no gain on the ViT (0.96\x), where it runs outside the scope it was published for, and 1.19\x on the Higgs MLP.
The shell constraint helps on the Higgs MLP for every Theta (up to 1.35\x with Theta-3B) and helps the two smaller models on the ViT.
Averaged over the three tasks (geometric mean), Theta-3B is the best plain variant (1.46\x), and the shell constraint improves all three models (1.58\x, 1.32\x, and 1.51\x for Theta-200M, 1B, and 3B), against 1.37\x for NiNo.

\paragraph{The pretrained decoder is what helps.}
Latent optimization with Theta's decoder replaced by a fixed random linear map, with everything else the same, is level with tuned Adam on the CNN (5,656 steps) and slower than it on the ViT (3,230) and Higgs (2,070).
The speedup therefore comes from what the decoder has learned about neural network weights, not from the reparametrization alone.

\paragraph{Comparison with weights written by an LLM.}
For contrast, we let an LLM agent (Claude Opus 5.5) write every weight of the same CNN itself, in the style of weight space programming \citep{takehi2026wsp}, with no optimizer and no gradients.
The agent took 23 model calls and about 38,500 generated tokens, and plateaued at 31.8\% test accuracy, far from the 66\% target (\cref{fig:cnn}).
Assuming a frontier model with about $10^{12}$ active parameters, those calls cost on the order of $10^{17}$--$10^{18}$ FLOPs.
Adam on Theta's latents reaches 66\% in under $10^{15}$ FLOPs including the frozen decoder: hundreds of times less compute, and a better network (\cref{app:cost}).

\subsection{A smoother latent space with the KL term}
\label{sec:kl}

Theta is pretrained as a variational autoencoder, as is D2NWG \citep{soro2025d2nwg}: besides reconstructing the weights, a KL term pulls its latent embeddings toward a Gaussian prior.
Does that make the latent space better behaved?
We perturb the embeddings $\vz$ of a trained ImageNet ResNet-18 and observe how quickly the decoded network breaks, for Theta-3B pretrained with and without the KL term (everything else equal).
We mix the embeddings with Gaussian noise,
\begin{equation}
  \vz_a \;=\; (1 - a)\, \vz + a \, \sigma \, \boldsymbol{\epsilon}, \qquad \boldsymbol{\epsilon} \sim \mathcal{N}(\mathbf{0}, \mathbf{I}),
  \label{eq:noise}
\end{equation}
where $\sigma$ is the root mean square of each model's own latents (0.95 with the KL term, 1.68 without), so that every noise level $a$ means the same noise-to-signal ratio for both.

\begin{wrapfigure}{r}{0.42\textwidth}
  \centering
  \vspace{-6pt}
  \includegraphics[width=\linewidth]{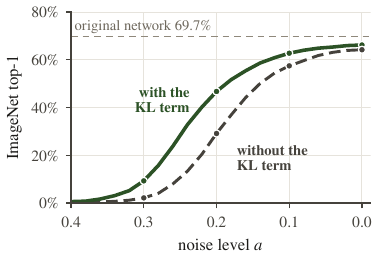}
  \caption{\textbf{The KL term makes the latent space more robust.} ImageNet top-1 accuracy of a ResNet-18 whose first window is decoded by Theta-3B from latents mixed with Gaussian noise (\cref{eq:noise}).}
  \label{fig:noise}
\end{wrapfigure}
We decode the first window of the network, its first 41 tensors (from \code{conv1} to \code{layer2.1.conv1}), keep the rest as it is, and measure ImageNet top-1 accuracy.
At $a = 0.4$ both decoded networks are at chance (\cref{fig:noise}).
As the noise falls, the network decoded by the variational Theta-3B recovers much earlier: at $a = 0.3$ it is at 9.3\% against 2.2\% without the KL term, at $a = 0.2$ at 46.8\% against 29.2\%, and at $a = 0.1$ at 62.8\% against 57.5\%.
Without noise the two are close (66.2\% against 64.2\%; original 69.7\%).
The KL term costs little in reconstruction here, and it widens the region around a network's embedding that still decodes to a working network.
That smoothness is what latent refinement and latent optimization rely on, since both move a network through the latent space.

\runin{The KL term helps latent optimization too.}
On the CIFAR-10 CNN of \cref{tab:lopt}, with plain latent optimization and the learning rate tuned for each model, Theta-3B reaches the target in 3,766 steps, against 4,456 without the KL term (2.1\x against 1.8\x fewer steps than Adam).

\subsection{Summary: the effect of scale}
\label{sec:scale}

Theta-3B achieves the best performance on most tasks.
Reconstruction and refinement improve monotonically with the size of Theta (\cref{fig:teaser}b; 55.0\% and 65.3\% average top-1 with Theta-3B), nearest-neighbor agreement on the domain improves slightly (\cref{tab:nn}), and plain latent optimization is fastest with Theta-3B on average (geometric mean of 1.33\x, 1.23\x, and 1.46\x for Theta-200M, 1B, and 3B; \cref{tab:lopt}), although Theta-200M remains the best model on the small CNN.

\section{Limitations}
\label{sec:limitations}

Theta is a first model of its kind, and the results above should be read with the following limitations in mind.

\paragraph{Reconstruction is lossy.}
A decoded network is not yet a drop-in replacement for the original.
Averaged over six vision networks, Theta-3B recovers 55.0\% top-1 accuracy from the encoder latents and 65.3\% after 10 refinement steps, against 77.7\% for the originals, and a gap remains after 200 steps (\cref{fig:steps}).
Some networks are much harder than others: ImageNet ViT-S is not recovered from the encoder latents by any model size and reaches only 30.6\% after 10 refinement steps with Theta-3B.
Networks with BatchNorm need their statistics recomputed on a few unlabeled batches, and 682 of the 50,000 training models are reconstructed with a negative $R^2$.
The compression is also modest (2\x).

\paragraph{Small evaluation networks.}
We evaluate functionally on small networks: CNNs with about 15k weights, ResNets and a ViT-S with 11--26M weights, and a 7.75M-parameter language model, while most of the training collection is larger (median 282M parameters).
For the large models that dominate the collection we report weight-space agreement ($R^2$) only, not task performance.
Whether refinement and latent optimization carry over to networks with billions of parameters is an open question; processing such a network as a single sequence is also beyond current memory budgets (\cref{fig:tokensize}), so Theta works on windows of 2,048 tokens and has no context across windows.

\paragraph{Latent optimization is measured in steps, not time.}
A latent step is slower than an Adam step, because it runs a forward and a backward pass through Theta's decoder: in our current implementation it takes 5--35\x the wall-clock time of an Adam step on one H100, depending on the task and the size of Theta, so the step reductions in \cref{tab:lopt} are not wall-clock speedups today.
Neither our implementation nor Theta itself is optimized for efficiency yet, and standard techniques such as quantization could reduce this cost significantly.
NiNo is applied only once every 1,000 steps, but it also incurs an overhead, which grows with the size of the optimized model \citep{knyazev2025nino}.

\paragraph{Latent optimization gains are uneven.}
The gains do not grow uniformly with the size of Theta, some Theta--task pairs are slower than tuned Adam (Theta-200M on the Higgs MLP and Theta-1B on the tiny ViT, both 0.97\x without the shell constraint), and the method is sensitive to the learning rate on the latents.
The shell constraint and its 1,500-step schedule were chosen on the CIFAR-10 CNN, and keeping the latents on the shell for a whole run can hurt on other tasks (\cref{app:lopt}).
All three tasks are small, the results are medians over 10 seeds, and a repeated run of the same CNN configuration can shift the median by about 200 steps because of non-deterministic GPU kernels.

\paragraph{Baselines and statistical power.}
The reconstruction and refinement results are single runs.
The NiNo baseline uses its one published checkpoint, with its default hyperparameters on the CNN, and it runs outside its published scope on the tiny ViT.
We do not compare with other weight-space models on shared benchmarks, because such benchmarks are only now being established \citep{ettling2026benchmarking}.
The comparison with weights written by an LLM is a single session of a single agent, and its compute is an order-of-magnitude estimate that rests on an assumed model size.

\paragraph{Seen and unseen networks.}
Three of the six vision networks are public ImageNet checkpoints that may be part of the training collection.
We argue that this matters little, since Theta sees each model about once, and the three vision networks and the language model from zoos outside the training collection are guaranteed to be unseen, but we do not report a direct measurement of the effect of training-set membership.

\paragraph{Capabilities we did not evaluate.}
Theta is pretrained with text conditioning and a variational latent space, but in this paper we only use it unconditionally and never sample from the prior.
All results come from the pretrained models as they are: we do not post-train or fine-tune Theta for any task.
Generating networks from a prompt, editing, merging, and distillation are therefore untested.
Theta also learns weight-space symmetries only implicitly; we do not report how equivalent networks (e.g., permuted copies) are embedded.

\paragraph{Data.}
The quality score relies on Hub metadata (downloads, likes, model cards, lineage), which favors popular and well-documented models and can be noisy; a few models above the intended size limit enter the collection because of wrong metadata.
The safety and license screens depend on what a repository declares about itself and, for safety, on the judgment of an LLM, so they reduce but cannot eliminate unsafe or mislabeled models.
The collection is limited to safetensors checkpoints from one hub at one point in time and to models of up to about 3B parameters, and the benefit of curation over an uncurated collection is so far supported by preliminary benchmarks only.

\paragraph{Compute estimates.}
All FLOP counts are analytic estimates (\cref{app:compute}), and the comparison of model size against pretraining tokens rests on a single longer run of Theta-200M.

\section{Conclusion}
\label{sec:conclusion}

Language models went from GPT-1 \citep{radford2018gpt1}, a pretrained model that hinted at what transfer could do, to GPT-4 \citep{openai2023gpt4} in a few years, by scaling pretraining and then learning to post-train it.
Theta is a first step of that kind for weight space: a family of models, each pretrained on 50,000 networks without labels, whose latent space already supports embedding networks, refining them, and training new ones in fewer steps, none of which it was trained for.

We see large potential in further scaling and post-training Theta for specific prompts: generating a model for a given dataset, optimizing and nowcasting training runs, distilling a large model into a small or specialized one on the fly, and other downstream tasks.
Our scaling results suggest that the next gains will come from larger models rather than from more tokens, and the limitations in \cref{sec:limitations} outline what has to improve on the way: reconstruction fidelity, the cost of a latent step, and evaluation on larger networks.
The models and code examples are publicly available, and we look forward to what the community builds with them.

\section*{Acknowledgments}

We are very thankful to our compute partners Lyceum, DCAI, and Nebius, to NVIDIA for the support in the Inception Program, to Google for the support in the Startups Cloud Program, and to Hugging Face for hosting the models this work learns from.
We thank our team members David Bucher, Martin Eigenmann, and Iman Zeraatcar for their work behind the scenes and helpful feedback.
We are also very thankful to SPRIND\footnote{\url{https://www.sprind.org/}} for funding Weight Space Labs through their Next Frontier AI Challenge.

\bibliographystyle{plainnat}
\bibliography{references}

\clearpage
\appendix
\section{Cost of Reading and Writing Weights with an LLM}
\label{app:cost}

This appendix gives the rough estimates behind the comparisons with weight space programming \citep{takehi2026wsp} in \cref{sec:intro,sec:lopt}.
They are order-of-magnitude estimates: the size of the LLMs involved is not public, and we \emph{assume} about $10^{12}$ active parameters, i.e., $2\times10^{12}$ FLOPs per processed token.

\paragraph{Reading weights as text.}
The released weight space programming logs \citep{takehi2026wsplogs} record 355,201 input tokens for the single-turn repair of the 171,664-weight car policy, about 2.1 tokens per weight.
In the Qwen3.5-0.8B editing experiment, one conversation (the 50-forward-pass budget, one of four) accumulated 1.51M input tokens, 97\% of them cached.
At 2 tokens per weight, reading all 0.8B weights of that model would take ${\approx}1.7$B tokens, or ${\approx}\,2\times10^{12} \cdot 1.7\times10^{9} \approx 3\times10^{21}$ FLOPs under the assumption above.
Fine-tuning the same model on 1B tokens costs ${\approx}\,6 \cdot 0.8\times10^{9} \cdot 10^{9} \approx 5\times10^{18}$ FLOPs, roughly 1,000\x less.
Encoding the whole model with Theta-3B's encoder (3.1M tokens of 256 weights) costs ${\approx}10^{16}$ FLOPs, under a minute on one H100.

\paragraph{Writing a small CNN.}
For the CNN of \cref{fig:cnn}, we measured the cost of the LLM-written network from the agent's session log: 23 model calls and about 38.5k output tokens (reasoning, code, and messages), of which about 31.6k went into writing the weights, plus 9 forward-pass runs on a laptop CPU and no gradient steps.
Run on its own, the task would read roughly 0.5--1M input tokens.
With $2\times10^{12}$ FLOPs per token over 0.05--1M processed tokens, this gives ${\approx}10^{17}$--$2\times10^{18}$ FLOPs.
For comparison, GPT-6 Astra used 20--29k output tokens per MinAtar policy it wrote from scratch \citep{takehi2026wsplogs}.

\paragraph{Latent optimization of the same CNN.}
Per step, Adam on Theta's latents needs a forward and a backward pass of Theta-200M's decoder (${\sim}10^{8}$ parameters) over the CNN's 126 tokens, ${\approx}\,6\times10^{8} \cdot 126 \approx 8\times10^{10}$ FLOPs, plus the CNN's own mini-batch (${\sim}3\times10^{9}$ FLOPs).
Over 2,822 steps that is ${\approx}2\times10^{14}$ FLOPs.
Adam on the weights alone needs ${\approx}2\times10^{13}$ FLOPs to reach 66\%.

\section{Dataset Details}
\label{app:dataset}

\begin{figure}[h]
  \centering
  \includegraphics[width=0.5\linewidth]{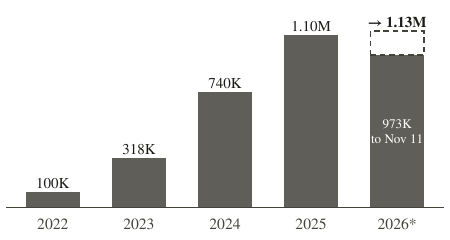}
  \caption{\textbf{Models created on the Hugging Face Hub per year.} $^*$2026 covers January to November 11; the dashed outline projects it to the end of the year at the same rate.}
  \label{fig:hubmodels}
\end{figure}

\begin{figure}[h]
  \centering
  \includegraphics[width=\linewidth]{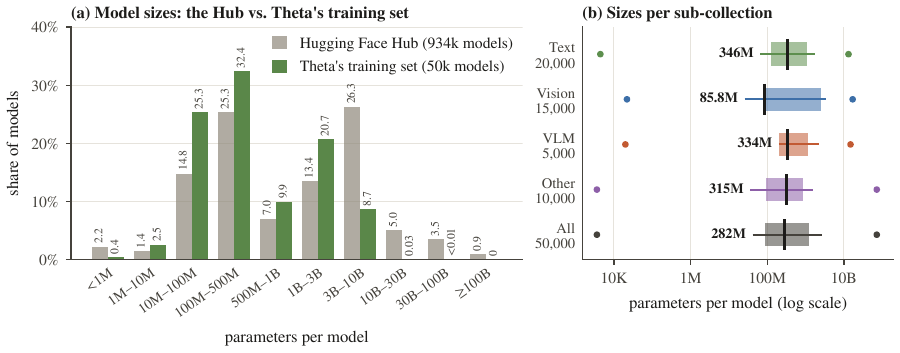}
  \caption{\textbf{Model sizes.} (a)~Share of models in each size bin for the Hub (the 934k models with safetensors weights and a parameter count in their metadata) and for Theta's 50,000 curated models. (b)~Parameters per model in each sub-collection (log scale). Box: 25th--75th percentile; whiskers: 10th--90th; tick: median; dots: minimum and maximum.}
  \label{fig:sizes}
\end{figure}

\Cref{fig:hubmodels,tab:hubyears} give the yearly statistics of the Hugging Face Hub that complement \cref{fig:hub}, and \cref{fig:sizes,tab:sizes} the sizes of the models in the curated collection (\cref{sec:sizes}).

\begin{table}[h]
  \centering
  \caption{\textbf{The Hugging Face Hub by year of model creation} (snapshot of November 11, 2026). Weight tokens (256 weights each) and median size count the models whose safetensors weights declare a parameter count. In parentheses: projection of 2026 to the end of the year at the same rate.}
  \label{tab:hubyears}
  \small
  \begin{tabular}{@{}lrrrr@{}}
    \toprule
    Year & Models created & With safetensors parameter count & Median parameters & Weight tokens \\
    \midrule
    2022 & 100,343 & 4,021 & 125M & 0.008T \\
    2023 & 317,826 & 29,814 & 184M & 0.41T \\
    2024 & 739,531 & 211,357 & 568M & 3.3T \\
    2025 & 1,099,095 & 337,087 & 878M & 7.5T \\
    2026 (to Nov 11) & 973,289 (1.13M) & 351,339 & 1.54B & 17.2T (19.9T) \\
    \midrule
    Total & 3,230,084 & 933,618 & 879M & \\
    \bottomrule
  \end{tabular}
\end{table}

\begin{table}[h]
  \centering
  \caption{\textbf{Parameters per model in the curated collection}, by sub-collection.}
  \label{tab:sizes}
  \small
  \begin{tabular}{@{}lrrrrrrrrr@{}}
    \toprule
    Sub-collection & Models & Mean & Min & 10th & 25th & Median & 75th & 90th & Max \\
    \midrule
    Text   & 20,000 & 701M  & 4.4k  & 66.6M & 124M  & 346M  & 1.10B & 1.79B & 13.2B \\
    Vision & 15,000 & 1.21B & 21.8k & 25.8M & 79.0M & 85.8M & 2.57B & 3.35B & 16.9B \\
    VLM    & 5,000  & 837M  & 19.9k & 202M  & 202M  & 334M  & 1.17B & 2.21B & 14.9B \\
    Other  & 10,000 & 640M  & 3.6k  & 36.3M & 94.6M & 315M  & 880M  & 1.56B & 72.1B \\
    \midrule
    All    & 50,000 & 855M  & 3.6k  & 41.6M & 85.9M & 282M  & 1.25B & 2.70B & 72.1B \\
    \bottomrule
  \end{tabular}
\end{table}

\paragraph{Architectures.}
Of the 50,000 models, 41,479 declare an architecture class in their metadata; these span 2,345 unique classes, 1,333 of which occur only once.

\paragraph{Domains used in \cref{sec:embed}.}
The domain labels of \cref{fig:population,tab:nn} come from each model's Hugging Face metadata (e.g., model's architecture class), which is slightly different from the four curation sub-collections: text, vision, audio, multimodal, tabular, and models without a type.
\section{Pretraining and Compute Details}
\label{app:training}

\subsection{Compute and throughput}
\label{app:compute}

Compute in \cref{tab:training} is estimated analytically as training FLOPs per token times the number of pretraining tokens $D$, with two terms per token: $6N$ for the dense layers (6 FLOPs per parameter, where $N = 12 d^2 L$ counts the transformer blocks), plus $12\, n\, d\, L$ for the attention (the query--key scores and the weighted sum of values, $4\, n\, d$ per layer in the forward pass, times 3 for training).
Here $n = 2{,}048$ is the window length in tokens, $d$ the hidden size, and $L$ the number of layers (encoder plus decoder).

Throughput per GPU is the training FLOPs per step (2.1M tokens times the FLOPs per token above), divided by the average wall-clock time per step and by the 8 GPUs.
The wall-clock time includes data loading, validation, and checkpointing, and the FLOP count covers only the transformer blocks, so this is a lower bound on what the GPUs compute.

\subsection{Token size}
\label{app:tokensize}

\paragraph{Memory estimates.}
The memory curves of \cref{fig:tokensize} are analytic estimates with a sequence length of $L_{\text{seq}} = \text{weights} / k$ (row padding ignored).
Memory-efficient attention kernels never store the $L_{\text{seq}} \times L_{\text{seq}}$ attention matrix \citep{dao2022flashattention}, so memory grows linearly in the sequence length.
For training we count activations of ${\approx}\,34 \cdot L_{\text{seq}} \cdot d$ bytes per layer \citep{korthikanti2023reducing} plus 16 bytes per parameter for weights, gradients, and optimizer state; for inference, bf16 weights plus the peak activations of one layer (${\approx}\,12 \cdot L_{\text{seq}} \cdot d$ bytes).
The reference lines mark the memory of a single H100 (80\,GB) and B300 (288\,GB).

\paragraph{Measured runs.}
The training-time panel is measured on Theta-1B with three token sizes at the same 2\x compression and the same number of weights per window, and with one run at 4\x compression (\cref{tab:tokensize}).
Smaller tokens mean more tokens per step and longer attention.

\begin{table}[h]
  \centering
  \caption{\textbf{Token-size runs of Theta-1B} on one 8\x H100 node. All runs see 524k weights per window and 1,024 windows per step. The time of the $k=128$ run is extrapolated to 80k steps from 131\,h at 47,450 steps.}
  \label{tab:tokensize}
  \small
  \begin{tabular}{@{}cccccc@{}}
    \toprule
    Token size $k$ & Latent size & Compression & Window (tokens) & Tokens per step & Time for 80k steps \\
    \midrule
    128 & 64  & 2\x & 4,096 & 4.2M & 221\,h (9\,d 5\,h) \\
    256 & 128 & 2\x & 2,048 & 2.1M & 107\,h (4\,d 11\,h) \\
    512 & 256 & 2\x & 1,024 & 1.0M & 51\,h (2\,d 3\,h) \\
    256 & 64  & 4\x & 2,048 & 2.1M & 102\,h (4\,d 6\,h) \\
    \bottomrule
  \end{tabular}
\end{table}

\section{Experimental Details and Additional Results}
\label{app:experiments}

\subsection{Embedding models}
\label{app:embed}

\begin{itemize}
  \item \textbf{One vector per model:} the mean of its 128-dimensional latents. The baseline without Theta is the mean of the model's raw 256-weight tokens.
  \item \textbf{Map (\cref{fig:population}):} t-SNE with cosine distance on the 128-dimensional vectors of Theta-1B. No labels are used.
  \item \textbf{Colors:} the domain; the seven most common model families (all others, including models without a family, as ``other''); or the parameter count on a log scale.
  \item \textbf{Nearest neighbor (\cref{tab:nn}):} every model is a query; its nearest other model (exact search on the 128- or 256-dimensional vectors) is a hit if it has the same label. Labels are the domain (six values; chance about 40\%) and the model family, i.e., the Hugging Face config \code{model\_type} (about 1,800 values; chance below 1\%).
\end{itemize}

\subsection{Reconstruction and refinement}
\label{app:recon}

\begin{itemize}
  \item \textbf{Networks:} a ResNet-18 on CIFAR-10 and a ResNet-18 on CIFAR-100 from the model zoos of \citet{schurholt2022modelzoos}, and a ViT-S on CIFAR-10 from our own model zoo, none of which Theta has seen; public ImageNet ResNet-18, ResNet-50, and ViT-S (torchvision and timm weights); and a small GPT-2-style model (6 layers, width 128, 7.75M parameters) on LM1B from our own language model zoo, which Theta has not seen either.
  \item \textbf{Reconstruction:} the network is sliced into 2,048-token windows (in \code{state\_dict} order), every window is encoded and decoded with no text description, and the decoded network is evaluated as it is on the test set of the original network. Networks with BatchNorm get their statistics recomputed on a few unlabeled batches.
  \item \textbf{Refinement:} Adam on the latents through the frozen decoder (learning rate 0.05, constant), matching the original weights only (\cref{eq:refine}); no training data. The default is 10 steps.
  \item \textbf{GPT-2 checkpoint:} trained by us on LM1B in NiNo's language-model setup \citep{knyazev2025nino}, but with Muon (learning rate 0.01 for the weight matrices and 0.0002 for the other parameters), a constant schedule, and batch size 32. It reaches a loss of 4.75 on the LM1B test file; a uniform guess over the vocabulary scores 10.8.
  \item \textbf{Evaluation:} single runs; ImageNet accuracy is measured on a validation set.
\end{itemize}

\Cref{tab:steps} lists the results for 0, 10, 50, and 200 refinement steps, including the Theta-200M pretrained for 320k steps.

\begin{table}[h]
  \centering
  \caption{\textbf{Refinement steps.} Top-1 accuracy (\%) after 0 (encoder latents), 10, 50, and 200 refinement steps; last row: next-token loss (lower is better). ``200M-4\x'' is Theta-200M trained for 320k steps.}
  \label{tab:steps}
  \resizebox{\linewidth}{!}{%
  \setlength{\tabcolsep}{3.5pt}
  \begin{tabular}{@{}lc cccc cccc cccc cccc@{}}
    \toprule
     & & \multicolumn{4}{c}{Theta-200M} & \multicolumn{4}{c}{Theta-200M-4\x} & \multicolumn{4}{c}{Theta-1B} & \multicolumn{4}{c}{Theta-3B} \\
    \cmidrule(lr){3-6} \cmidrule(lr){7-10} \cmidrule(lr){11-14} \cmidrule(l){15-18}
    Network & Orig. & 0 & 10 & 50 & 200 & 0 & 10 & 50 & 200 & 0 & 10 & 50 & 200 & 0 & 10 & 50 & 200 \\
    \midrule
    ResNet-18, CIFAR-10 (unseen)  & 86.3 & 79.0 & 80.6 & 82.2 & 82.7 & 75.3 & 82.0 & 82.7 & 83.4 & 82.0 & 82.7 & 83.0 & 84.3 & 83.0 & 84.4 & 84.4 & 84.7 \\
    ResNet-18, CIFAR-100 (unseen) & 69.6 & 59.1 & 63.2 & 65.4 & 66.3 & 58.1 & 65.0 & 66.6 & 67.0 & 58.2 & 65.9 & 67.0 & 67.7 & 60.3 & 65.4 & 67.2 & 67.9 \\
    ViT-S, CIFAR-10 (unseen)      & 85.1 & 39.2 & 60.9 & 63.0 & 75.3 & 62.5 & 72.6 & 77.3 & 80.7 & 64.1 & 74.7 & 81.0 & 82.7 & 73.3 & 81.8 & 83.2 & 84.0 \\
    ResNet-18, ImageNet           & 69.7 & 34.0 & 42.6 & 54.5 & 58.3 & 29.4 & 51.2 & 59.4 & 61.6 & 45.8 & 54.1 & 59.4 & 62.1 & 52.3 & 62.4 & 64.5 & 63.2 \\
    ResNet-50, ImageNet           & 76.3 & 16.2 & 19.9 & 41.9 & 53.4 & 15.8 & 42.6 & 62.3 & 68.5 & 35.8 & 52.7 & 66.6 & 68.8 & 60.4 & 67.4 & 71.3 & 72.3 \\
    ViT-S, ImageNet               & 79.4 & 0.1 & 0.1 & 0.1 & 0.2 & 0.3 & 0.5 & 1.4 & 3.8 & 0.3 & 0.6 & 2.4 & 11.1 & 0.8 & 30.6 & 40.4 & 46.8 \\
    \midrule
    Average                       & 77.7 & 37.9 & 44.6 & 51.2 & 56.0 & 40.2 & 52.3 & 58.3 & 60.8 & 47.7 & 55.1 & 59.9 & 62.8 & 55.0 & 65.3 & 68.5 & 69.8 \\
    \midrule
    GPT-2, LM1B (unseen; loss $\downarrow$) & 4.75 & 7.69 & 6.28 & 5.94 & 5.68 & 8.52 & 6.58 & 6.11 & 5.73 & 7.55 & 6.21 & 5.65 & 5.60 & 6.49 & 5.75 & 5.25 & 5.19 \\
    \bottomrule
  \end{tabular}}
\end{table}

\subsection{Latent optimization}
\label{app:lopt}

\paragraph{Tasks.}
\begin{itemize}
  \item \textbf{CIFAR-10 CNN} (the C10-16 task of NiNo \citep{knyazev2025nino}): three $3\times3$ convolutional layers (16, 32, 32 channels, ReLU, no normalization), global average pooling, and a linear classifier; 14,666 weights. Target: 66\% test accuracy within 10,000 steps.
  \item \textbf{Tiny ViT on CIFAR-10:} patch size 4, width 64, 3 blocks, 4 heads; 108,554 weights. Target: 64.8\% test accuracy, the final level of Adam at a constant rate of 0.001 after 4,000 steps.
  \item \textbf{Higgs MLP:} an MLP on the Higgs tabular task \citep{baldi2014higgs} with 28 input features, two hidden layers of width 64, and 2 outputs; 6,146 weights. Target: 71.6\% test accuracy, the final level of Adam at a constant rate of 0.003 after 3,000 steps.
\end{itemize}

\paragraph{Protocol.}
Batch size 128; the test accuracy is evaluated during training, and the metric is the first step at which it reaches the target, as a median over 10 fresh random initializations (seeds 2000--2009).
All settings (learning rates, schedules, and the shell schedule) were chosen on separate seeds.
\Cref{fig:cnn} shows seed 2005, the seed closest to both medians, as the best test accuracy so far.

\paragraph{Adam on the weights.}
CNN: the published rate 0.003 (7,934 steps) and the tuned rate 0.006 (5,804), both constant, as in NiNo's protocol.
Tiny ViT: 0.005 with a cosine decay and 800 warm-up steps (3,060).
Higgs MLP: 0.006 with a cosine decay (1,730).
As a control for the CNN, we also ran Adam with a cosine decay on the tuning seeds: at rate 0.006 it needs the full 10,000-step budget to pass 66\% (median at step 6,860) and ends at 62.7\% with a 5,000-step budget, so a decay does not help Adam on this task, where the network is still far from converged.

\paragraph{Latent optimization.}
Each Theta is frozen and decodes the weights as in \cref{eq:lopt}; the network's tokens form one unpadded window (126 latent tokens of 128 numbers for the CNN, i.e., 16,128 trained numbers for 14,666 weights), and the same mini-batches and loss are used as for Adam.
The learning rate and the schedule of each Theta are tuned per task on separate seeds (e.g., a constant rate of 0.03 for Theta-200M on the CNN).
The \emph{random decoder} baseline uses one setting per task (CNN: constant rate 0.006; ViT: 0.003 with a cosine decay and 400 warm-up steps; Higgs: a cosine decay).

\paragraph{NiNo.}
We run the published NiNo checkpoint with its own code and protocol: Adam is the base optimizer, the weights are recorded every 200 steps, and after five records the NiNo model replaces one Adam step by a jump several intervals ahead, with the horizon decaying from $K=40$ to 1 over training (published defaults: period 1,000, $K=40$).
On the CNN, NiNo needs 3,542 steps on top of Adam at the tuned rate 0.006 and 3,854 at the published rate 0.003; a repeat of the first run gave 3,752 steps, which indicates the run-to-run variation of this task under non-deterministic GPU kernels.
On the Higgs MLP and the tiny ViT, \cref{tab:lopt} reports the published defaults on top of the tuned Adam; choosing $K$ and the period by validation per task gives 1,450 and 3,140 steps.
For the tiny ViT, NiNo relies on a graph builder for vision transformers that its code marks as experimental, and the $4\times4$ patch embedding has to be declared as an equivalent $1\times1$ convolution because the published model reads at most a $3\times3$ kernel per edge; these results are therefore outside the scope NiNo was published for.

\paragraph{Shell constraint: ablation.}
\Cref{tab:shell} compares variants of the constraint on the CNN and on NiNo's FashionMNIST variant of the task (FM-16: the same CNN with 14,378 weights, published Adam rate 0.006, target 89.5\%), with Theta-200M and a learning rate of 0.03.
Keeping every token on the shell for the whole run, the most direct reading of \citet{asefaw2026weightclip}, helps on CIFAR-10 but is slower than Adam on FashionMNIST.
Holding the tokens on the shell only for the first 1,500 steps, and afterwards rescaling only the decoder's input, is the best or tied-best variant on both tasks, which is why we use it as the shell constraint in the main text.
A padded 512-token window improves the results further (2,410 steps on the CNN, 3.3\x fewer than Adam); the main text reports the unpadded setting for all models.

\begin{table}[h]
  \centering
  \caption{\textbf{Variants of the shell constraint} with Theta-200M: steps to the target (median of 10 seeds) and speedup over Adam at the published rate (7,934 steps on CIFAR-10; 8,628 on FashionMNIST, where 8 of 10 Adam runs reach the target). The row marked with $^\dagger$ is the shell constraint of the main text.}
  \label{tab:shell}
  \small
  \begin{tabular}{@{}ll rl rl@{}}
    \toprule
    Window & Latent norm & \multicolumn{2}{c}{CIFAR-10 CNN} & \multicolumn{2}{c}{FashionMNIST CNN} \\
    \midrule
    Unpadded (126 tokens) & free (plain) & 3,534 & (2.25\x) & 6,948 & (1.24\x) \\
    & shell for the whole run & 3,276 & (2.42\x) & -- & \\
    & shell for the first 1,500 steps, then free & 2,924 & (2.71\x) & 6,382 & (1.35\x) \\
    & shell for the first 1,500 steps, then decoder-side rescaling$^\dagger$ & 2,822 & (2.81\x) & -- & \\
    \midrule
    Padded (512 tokens) & free (plain) & 3,132 & (2.53\x) & 5,666 & (1.52\x) \\
    & shell for the whole run & 2,809 & (2.82\x) & 8,846 & (0.98\x) \\
    & decoder-side rescaling only & 2,964 & (2.68\x) & 5,175 & (1.67\x) \\
    & shell for the first 1,500 steps, then free & \best{2,410} & (\best{3.29\x}) & 5,160 & (1.67\x) \\
    & shell for the first 1,500 steps, then decoder-side rescaling & \best{2,410} & (\best{3.29\x}) & \best{4,903} & (\best{1.76\x}) \\
    \bottomrule
  \end{tabular}
\end{table}

\paragraph{Why the shell matters.}
Networks trained by Adam in weight space stay on the shell when they are encoded (token norm 11.1--11.5 over 10,000 steps of the CNN with Theta-200M), whereas the latents trained by plain latent optimization leave it (norm 11.1 $\rightarrow$ 21.0 after 5,000 steps and 24.9 after 10,000).
Re-encoding the weights that plain latent optimization produces gives tokens back on the shell (norm 12.3 after 10,000 steps), so the growth of the norm is a drift of the latents, not of the weights.

\begin{figure}[h]
  \centering
  \includegraphics[width=\linewidth]{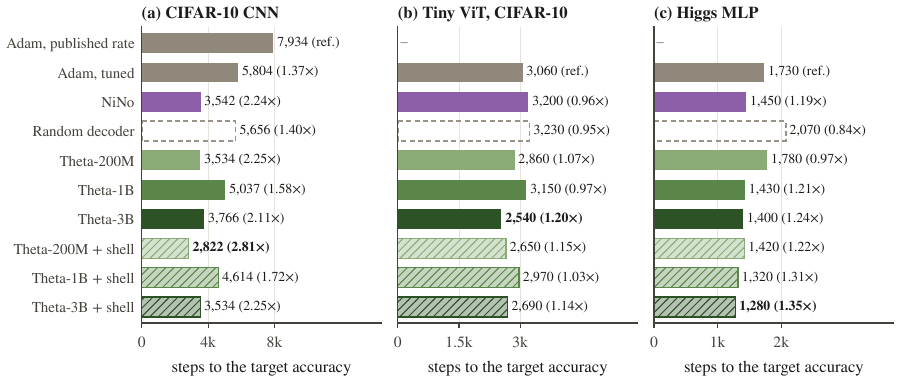}
  \caption{\textbf{Latent optimization on the three tasks:} steps to the target test accuracy (median of 10 seeds) and, in parentheses, the speedup over the reference Adam of each task (``ref.''). Hatched bars: with the shell constraint. Same numbers as \cref{tab:lopt}.}
  \label{fig:loptbars}
\end{figure}

\Cref{fig:loptbars} shows the results of \cref{tab:lopt} as bars.

\subsection{Noise sweep}
\label{app:noise}

\begin{itemize}
  \item \textbf{Models:} Theta-3B with and without the KL term, both at 80k steps; the KL term is the only difference.
  \item \textbf{Noise:} \cref{eq:noise} with $\sigma$ the root mean square of each model's own latents (0.95 with the KL term, 1.68 without); one noise sample per level, 21 levels from $a=0.4$ to $a=0$.
  \item \textbf{Decoded part:} the first window of an ImageNet ResNet-18, its first 41 tensors (\code{conv1} to \code{layer2.1.conv1}); the rest of the network is kept as it is.
  \item \textbf{Evaluation:} ImageNet top-1 accuracy on a validation set; the original network reaches 69.7\%.
\end{itemize}

\end{document}